%% file: main.tex
\documentclass[conference]{IEEEtran}
\IEEEoverridecommandlockouts
\usepackage{cite}
\usepackage{amsmath,amssymb,amsfonts}
\usepackage{algpseudocode}
\usepackage{graphicx}
\usepackage{textcomp}
\usepackage[table]{xcolor}
\def\BibTeX{{\rm B\kern-.05em{\sc i\kern-.025em b}\kern-.08em
    T\kern-.1667em\lower.7ex\hbox{E}\kern-.125emX}}

\usepackage{tabularx}
\usepackage{booktabs}
\usepackage{algorithm}
\usepackage{pifont}   %
\usepackage{makecell} %
\usepackage{enumitem}
\usepackage{tikz}
\usetikzlibrary{positioning}

\usepackage[most]{tcolorbox}
\usepackage{listings}
\usepackage[hidelinks]{hyperref}

\begin{document}

\title{\textsc{BridgeSQL}: Bridging the Synthesis-Execution Gap in Text-to-SQL with Execution-Grounded Data Curation
}

\author{\IEEEauthorblockN{Yin Zhu, Yifu Liu, Teng Cao, and Bin Yang}
\IEEEauthorblockA{\textit{Alibaba Group} \\
Hangzhou, China \\
\{sherlin.zy, zhencang.lyf, caoteng.ct, lingming.yb\}@alibaba-inc.com}%
\thanks{\textit{Yin Zhu and Yifu Liu are co-first authors.}}%
\thanks{\textit{Accepted at the 2026 IEEE International Conference on Data Mining (ICDM 2026).}
  \textcopyright~2026 IEEE. Personal use of this material is permitted. Permission from IEEE must be obtained for all other uses, in any current or future media, including reprinting/republishing this material for advertising or promotional purposes, creating new collective works, for resale or redistribution to servers or lists, or reuse of any copyrighted component of this work in other works.}
}

\IEEEaftertitletext{\vspace{-2\baselineskip}}
% Keep the publication note in the left column and align both columns on page one.
\addtolength{\textheight}{16pt}
\AddToHookNext{shipout/after}{\global\advance\textheight by -16pt\relax}
\maketitle

\begin{abstract}
From-scratch data synthesis has emerged as a promising approach for training Text-to-SQL models, yet a critical Synthesis-Execution Gap persists: existing pipelines produce structurally rich schemas and candidate queries but often lack sufficiently informative populated databases, limiting execution-grounded data curation and training.
We propose \textsc{BridgeSQL}, a pipeline-agnostic, execution-grounded framework for data curation designed as a downstream stage of from-scratch synthesis pipelines.
\textsc{BridgeSQL} introduces two core mechanisms: (1) Code-Driven Database Population, which transforms empty schemas into realistic, large-scale databases via LLM-generated code, and (2) Execution-Grounded Peer Review, which uses multi-model agreement over execution results to screen candidates and construct training targets.
The resulting curated datasets naturally support both Supervised Fine-Tuning and Reinforcement Learning from Verifiable Rewards.
Using the same SFT recipe on a 7B model, \textsc{BridgeSQL}-48k achieves 60.1\% average execution accuracy across seven cross-domain benchmarks, surpassing the 58.2\% achieved by \textsc{SynSQL}-2.5M; GRPO-based RLVR further raises its performance to 61.7\%.

\end{abstract}

\begin{IEEEkeywords}
Text-to-SQL, Data Curation, Database Population, Execution-Grounded Screening, Reinforcement Learning
\end{IEEEkeywords}

\input{chapters/introduction}

\input{chapters/related_work}

\input{chapters/methods}

\input{chapters/experiments}

\input{chapters/conclusion}


\end{document}

%% file: chapters/introduction.tex
\section{Introduction}
\label{sec:Introduction}

Text-to-SQL parsing, which translates natural language questions into executable SQL queries, is fundamental to democratizing database access.
Post-training Small Language Models (SLMs) on domain-specific data has emerged as the prevailing paradigm~\cite{resdsql, reasoning-sql}, offering advantages in cost, controllability, and data privacy over closed-source APIs~\cite{dail-sql, din-sql, chess}.
The efficacy of this paradigm hinges on the availability of large-scale, high-quality training data~\cite{arctic-r1, excot}, making data synthesis a critical frontier as manual annotation remains prohibitively expensive.

Among synthesis strategies, from-scratch methods~\cite{omnisql, dusql, sense} that generate novel database schemas and Question-SQL pairs have shown the greatest potential for out-of-domain generalization, surpassing augmentation approaches limited by source database diversity~\cite{text2sql-flow, ringsql, evolsql}.
These methods have made significant progress in data generation: producing structurally diverse schemas, complex SQL patterns, and applying semantic-level quality control such as LLM-as-Judge and embedding-based filtering.
However, a fundamental \textbf{Synthesis-Execution Gap} persists: the generated databases contain few or no data records, rendering execution feedback unavailable for rigorous data curation.
As a result, while the synthesis pipeline produces data that is structurally sound, it cannot leverage the deterministic comparison signal that SQL execution naturally affords.

This gap manifests in two concrete limitations.
First, \textit{data quality remains inadequately assessed}.
Semantic-level checks (lexical matching, LLM scoring) cannot detect errors that only surface at execution time, such as foreign-key misinterpretations, invalid literal references, or queries that return empty results on any realistic data instance.
In real-world usage, SQL queries are executed against populated databases and return informative results; this inherent executability makes execution a natural signal for identifying and filtering low-quality samples.
Yet current synthesis pipelines often lack sufficiently informative populated databases to fully leverage this signal, leaving data quality to be judged primarily by semantic heuristics.
Second, \textit{the synthesized data are incompatible with execution-based training}.
Reinforcement Learning from Verifiable Rewards (RLVR) has proven effective for code and reasoning tasks, but requires an interactive environment to provide reward signals.
Without populated databases, synthesized data can only support Supervised Fine-Tuning (SFT), leaving stronger training paradigms inaccessible.

\begin{figure}[t]
  \centering
  \includegraphics[width=0.3\textwidth]{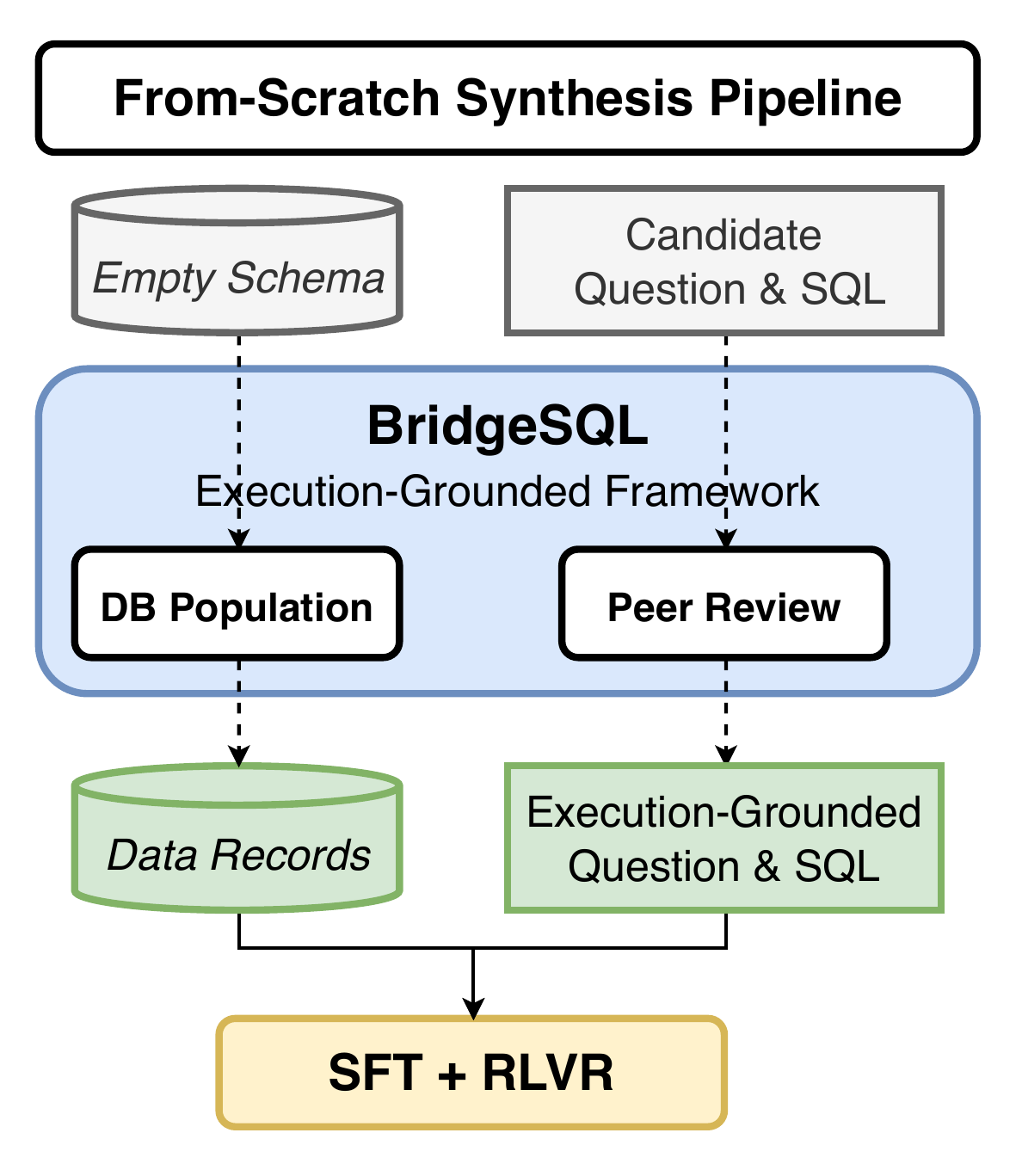}
  \caption{Overview of \textsc{BridgeSQL}. From-scratch synthesis pipelines produce empty database schemas and candidate Question-SQL pairs. \textsc{BridgeSQL} populates databases with realistic records and screens candidates through execution feedback, enabling both SFT and RLVR training.}
  \label{fig:simple_frame}
\end{figure}

To bridge this gap, we propose \textsc{BridgeSQL}, an \textbf{execution-grounded framework for data curation} that operates as a downstream stage, using database schemas and candidate Question-SQL pairs as its interface to upstream from-scratch synthesis pipelines, as illustrated in Fig.~\ref{fig:simple_frame}.
\textsc{BridgeSQL} transforms raw synthetic outputs into training-ready data through two core mechanisms: (1)~a code-driven database population module that constructs realistic, large-scale database instances from empty schemas, and (2)~an execution-grounded peer review mechanism that uses multi-model agreement on execution results to screen candidate questions and construct training targets.
The resulting populated databases further serve as interactive environments that naturally enable RLVR training, unlocking stronger training paradigms without additional infrastructure.
Through this interface, \textsc{BridgeSQL} is pipeline-agnostic by design: curation is decoupled from the internal generation procedure, and we demonstrate its applicability to two distinct upstream sources.

Our main contributions are as follows:
\begin{itemize}[nosep]
  \item We identify the \textbf{Synthesis-Execution Gap} in current Text-to-SQL data synthesis and propose \textsc{BridgeSQL}, a downstream, execution-grounded framework that bridges raw synthetic data to executable, training-ready resources.
  \item We design two complementary mechanisms: \textbf{Code-Driven Database Population} that transforms empty schemas into densely populated databases, and \textbf{Execution-Grounded Peer Review} that uses multi-model execution agreement for automatic quality screening and target construction.
  \item Extensive experiments show that execution-grounded curation can outweigh raw data scale even under SFT alone: at 7B, \textsc{BridgeSQL}-48k achieves 60.1\% average execution accuracy across seven benchmarks, surpassing the SFT-only \textsc{SynSQL}-2.5M baseline (58.2\%) with roughly 52$\times$ fewer training pairs. RLVR provides complementary gains, raising \textsc{BridgeSQL}-48k to 61.7\%, while \textsc{BridgeSQL}-5k reaches 60.7\%.
\end{itemize}

Our code is publicly available for reproduction.\footnote{\url{https://github.com/alibaba/XiYan-SQL/tree/main/BridgeSQL}}

%% file: chapters/related_work.tex
\section{Related Work}

\subsection{Text-to-SQL Data Synthesis}

With manual annotation prohibitively expensive, SFT- and RLVR-based post-training of Text-to-SQL SLMs increasingly relies on synthesized data, whose quality and diversity are critical~\cite{arctic-r1, excot, reasoning-sql, sql-r1}.

Schema-based augmentation methods~\cite{sing-sql, ringsql, evolsql, text2sql-flow} expand upon existing human-curated databases, but their generalization is bottlenecked by the limited diversity of source schemas.
To overcome this, from-scratch methods synthesize novel databases and queries without relying on existing datasets.
SENSE~\cite{sense} generates new domains and schemas via strong LLMs, applying preference learning with execution-based labeling on existing databases.
\textsc{DuSQL}~\cite{dusql} constructs Question-SQL pairs via grammar-based SQL generation followed by human paraphrasing and review.
\textsc{SynSQL}~\cite{omnisql} introduces a wide-domain pipeline with controllable stages, producing large-scale resources including schemas, queries, and chain-of-thought solutions.

However, their quality control remains at the semantic level, relying on LLM-based scoring, embedding similarity, or prompt-level constraints.
Such approaches cannot detect errors that only surface at execution time, such as foreign-key misinterpretations or queries that return empty results on any realistic data instance.
SQL is inherently executable and produces concrete results against real databases, making execution a natural comparison signal for this domain.
Recent work has demonstrated the effectiveness of execution-based rewards for SQL training~\cite{sql-r1, arctic-r1}, where models are refined through feedback from database execution environments.
However, for from-scratch synthetic data, empty or sparsely populated databases provide execution feedback that is often too weak for reliable quality screening or RLVR training.
In our analysis of the 1,022-database \textsc{SynSQL} subset used in this study, 47.1\% of successfully executed queries return empty results, and 97.7\% of the non-empty outputs contain at most two rows, limiting their discriminative value for result-based verification.
This highlights a key distinction: \textit{executability} alone does not imply \textit{usefulness} for result-based comparison.

\textsc{BridgeSQL} addresses this gap as a pipeline-agnostic, execution-grounded framework for downstream data curation: by populating databases at scale and leveraging multi-model consensus on execution results, it transforms raw synthetic outputs into consensus-screened, training-ready data.

\subsection{Database Population}

Database population is a fundamental task in database management and benchmarking, aiming to populate database schemas with real or synthetic data.

Existing approaches include statistical methods based on Bayesian networks or copulas~\cite{bayesian, copula}, deep generative models such as CTGAN~\cite{CTGAN} and TimeGAN~\cite{TimeGAN}, and standardized toolkits like SDV~\cite{SDV}. More recently, LLM-based methods, such as GReaT~\cite{GReaT} and Pred-LLM~\cite{Pred-LLM}, have shown promising results in generating realistic tabular data. Most such general-purpose generators require substantial real tabular data to learn underlying distributions.

Query-aware test-database generation offers a complementary direction.
\textsc{ParSEval}~\cite{parseval} encodes operator behaviors in SQL logical plans as branch-coverage constraints to generate compact instances for detecting inequivalent queries.
A question-conditioned approach~\cite{synsql_db} synthesizes relational instances from a question and schema without the gold SQL, using constraint-aware critique and refinement.
These methods tailor test instances to particular evaluation inputs; \textsc{BridgeSQL} instead populates each schema once from metadata, producing a reusable environment for many candidate queries, execution-result consensus, and RLVR.

%% file: chapters/methods.tex
\section{Methods}

\subsection{Overall Framework}

\begin{figure*}[t]
    \includegraphics[width=1.0\linewidth]{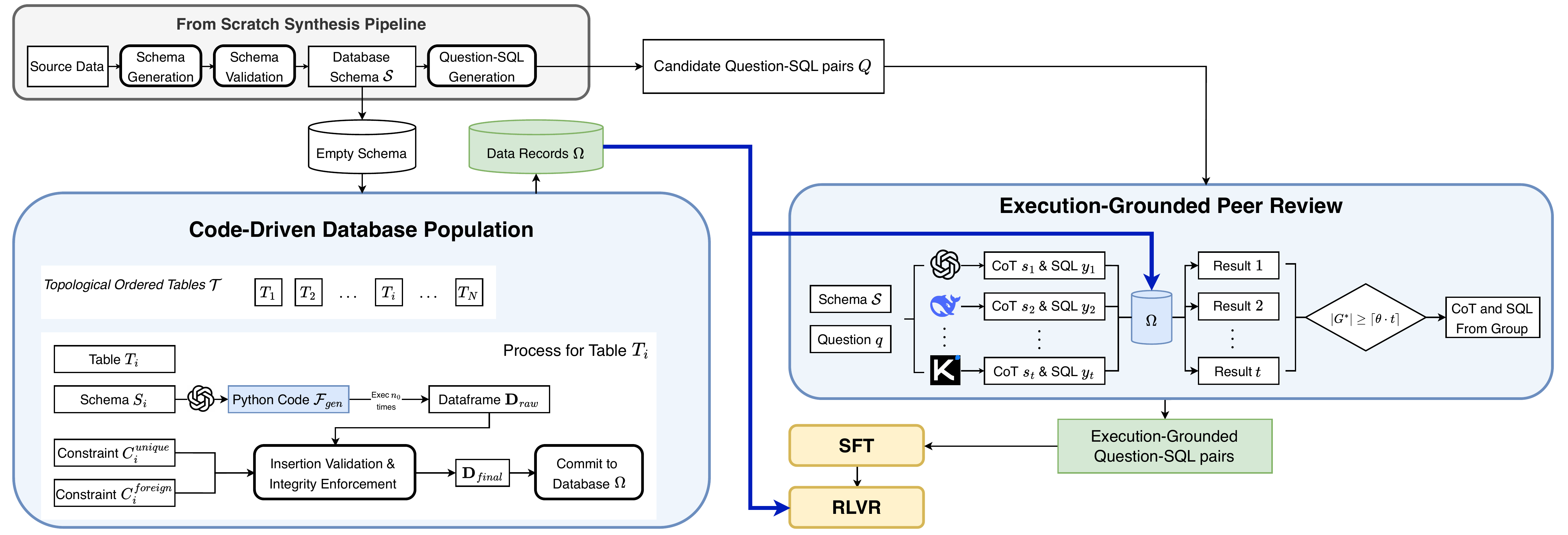}
    \caption{Schematic overview of \textsc{BridgeSQL}. The upstream from-scratch synthesis pipeline (top) produces database schemas and candidate Question-SQL pairs. \textsc{BridgeSQL} (bottom) consists of two modules: Code-Driven Database Population transforms empty schemas
  into densely populated databases $\Omega$, and Execution-Grounded Peer Review screens candidates through multi-model agreement on execution results. Bold blue arrows highlight the dual role of the populated database in both quality screening and RLVR training.}
    \label{fig:full_frame}
\end{figure*}

As illustrated in Fig.~\ref{fig:full_frame}, \textsc{BridgeSQL} is a pipeline-agnostic, execution-grounded framework for data curation designed as a downstream stage of from-scratch synthesis pipelines.
Given the outputs of an upstream method, namely a set of database schemas and candidate Question-SQL pairs, \textsc{BridgeSQL} transforms these raw synthetic artifacts into consensus-screened, training-ready data through two core modules: \textbf{Code-Driven Database Population} and \textbf{Execution-Grounded Peer Review}.

The first module, Code-Driven Database Population (Section~\ref{sec:Code-Driven Database Population}), addresses the absence of executable environments.
It transforms empty database schemas into densely populated, semantically realistic database instances, establishing the foundation for all subsequent execution-based operations.
This populated database serves a dual role: it provides the execution environment for quality screening during data curation, and later functions as the interactive environment for RLVR training.

The second module, Execution-Grounded Peer Review (Section~\ref{sec:Execution-Grounded Peer Review}), leverages the populated database to perform execution-based quality screening.
For each candidate question, an ensemble of diverse LLMs independently generates SQL queries with chain-of-thought reasoning.
These queries are executed against populated databases, and a consensus-based voting mechanism filters the candidate pool based on execution-result agreement and constructs consensus-supported training targets.

Together, the consensus-screened Question-SQL pairs and populated databases support a two-stage SFT--RLVR training procedure, with the databases providing execution-based reward signals during RLVR (Section~\ref{sec:training}).

\subsection{Code-Driven Database Population}
\label{sec:Code-Driven Database Population}
The foundational step of \textsc{BridgeSQL} is to transform the static, ``empty'' schemas from the upstream synthesis pipeline into fully populated, executable database environments. This is the prerequisite for any execution-based data validation or training paradigm. 
To achieve this, we introduce a novel Code-Driven Database Population technique, the workflow of which is detailed in Algorithm~\ref{alg:database_population}. 
This method systematically populates a database with large-scale, consistent, and semantically plausible data records.

\begin{algorithm}[t]
\small
\caption{Code-Driven Database Population}
\label{alg:database_population}
\begin{algorithmic}[1]
\Require 
    Tables $\mathcal{T}$ in topological order; Table schema format $\mathcal{S}$; Constraints $\{ C^{unique}_i \}_{i=1}^N$ and $\{ C^{foreign}_i \}_{i=1}^N$; Language Model $\mathcal{L}$; Initial row count $n_0$.
\Ensure 
    Populated Database Instance $\Omega$.

\State Initialize $\Omega \leftarrow \emptyset$

\For{$T_i \in \mathcal{T}$ with columns $C_i=\{c_1, \dots, c_k\}$}
    \Statex \textbf{Step 1: Code Generation and Initialization}
    \State $\mathcal{F}_{gen} \leftarrow \mathcal{L}(\textsc{Prompt}(S_i))$
    \State $\mathbf{D}_{raw} \leftarrow \{ \textsc{Execute}(\mathcal{F}_{gen}) \}_{j=1}^{n_0}$

    \Statex \textbf{Step 2: Table Data Insertion Validation}
    \State $C_{val} \leftarrow \{c \in C_i \mid \texttt{INSERT}(T_i, c, \mathbf{r}_1[c]) \}$
    \State $\mathbf{D}_{c} \leftarrow \pi_{C_{val}}(\mathbf{D}_{raw})$
    \State $\mathbf{D}_{rc} \leftarrow \{ \mathbf{r} \in \mathbf{D}_{c} \mid \forall c \in C_{val}, \texttt{INSERT}(T_i, c, \mathbf{r}[c]) \}$

    \Statex \textbf{Step 3: Integrity Constraint Enforcement}

    \For{$c_u$ in $C^{unique}_i$}
        \State $\mathbf{D}_{rc} \leftarrow \textsc{Deduplicate}(\mathbf{D}_{rc}, c_u)$
    \EndFor

    \For{$FK(T_i.c_{src} \to T_{ref}.c_{ref}) \in C^{foreign}_i$ } 
        \State $\mathbf{d}_{ref} \leftarrow \pi_{c_{ref}}(\Omega[T_{ref}])$
        \State $\mathbf{D}_{rc} \leftarrow \textsc{EnforceFK}(\mathbf{D}_{rc}, c_{src}, \mathbf{d}_{ref})$
    \EndFor
    \State $\mathbf{D}_{final} \leftarrow \mathbf{D}_{rc}$
    \State $\Omega[T_i] \leftarrow \mathbf{D}_{final}$
\EndFor

\State \Return $\Omega$
\end{algorithmic}
\end{algorithm}

\noindent \textbf{Preliminaries}\hspace{1em}
We first validate the schema to ensure it forms a Directed Acyclic Graph (DAG) regarding table dependencies, which allows us to establish a topological sort.
Adhering to this order is crucial for maintaining referential integrity, as independent (parent) tables must be populated before their dependent (child) tables due to foreign key constraints.

Given the topologically ordered table sequence $\mathcal{T}$, each table $T_i$ has columns $C_i$, with unique-key and foreign-key constraints $C_i^{unique}$ and $C_i^{foreign}$.
We represent the schema for the database as $\mathcal{S}=\{S_i\}_{i=1}^{N}$ using a structured format such as M-Schema~\cite{xiyansql_pre}, which encodes column semantics, data types, and key specifications for LLM-guided code generation.

\noindent \textbf{Code Generation and Initialization}\hspace{1em}
Directly prompting an LLM to generate thousands of rows in formats such as CSV or JSON is expensive and context-intensive, while making it difficult to preserve schema constraints and realistic distributions at scale.
At the other extreme, manually writing a tailored generator for every schema provides precise control but does not scale to large, heterogeneous schema collections.

To overcome these challenges, we propose an LLM-guided, code-driven approach.
This paradigm is inspired by recent advances in LLM-based agents and code generation~\cite{codex, alphacode, qwen3_coder}, which advocate for the separation of concerns: \textit{using LLMs for high-level understanding and reasoning, while offloading precise, repetitive execution to external tools or code.}
Instead of asking the LLM to generate the data itself, we task it with a more suitable role: acting as a ``schema-aware programmer''.

Specifically, we instruct a powerful LLM, $\mathcal{L}$, to generate the Python function, denoted as $\mathcal{F}_{gen}$. 
This process is formalized as $\mathcal{F}_{gen} \leftarrow \mathcal{L}(\textsc{Prompt}(S_i))$, where $\textsc{Prompt}(S_i)$ is a structured prompt engineered from the table's schema $S_i$.
The LLM acts as a \textit{schema-aware programmer}: rather than producing data directly, it writes code that encodes domain-appropriate generation logic, such as sampling ages from a normal distribution or drawing categorical values according to realistic proportions.
Although each invocation of $\mathcal{F}_{gen}$ produces only a single data row, the distribution-aware logic embedded in the code ensures that repeated execution yields a statistically coherent and semantically plausible dataset.
The generated function leverages robust libraries such as Faker and NumPy~\cite{numpy} for controlled randomness and format compliance.
Upon generation, $\mathcal{F}_{gen}$ is first executed in a sandboxed environment to verify its syntactic correctness and return format.
We then iteratively execute $\mathcal{F}_{gen}$ for $n_0$ times to produce a candidate dataframe $\mathbf{D}_{raw} = \{\mathbf{r}_1, \mathbf{r}_2, \dots, \mathbf{r}_{n_0}\}$, where each row $\mathbf{r}_j$ is a tuple of $k$ values corresponding to the columns of the table.

\noindent \textbf{Table Data Insertion Validation}\hspace{1em}
To ensure schema compliance, we simulate Data Manipulation Language (DML) \texttt{INSERT} operations and perform the following validation steps:
1. Column-wise Consistency Check: By performing an \texttt{INSERT} check, we first filter for a set of valid columns $C_{val}$ from $C_i$ with a sampled row $\mathbf{r}_1$, obtaining a projected dataframe $\mathbf{D}_{c}$.
2. Row-wise Filtering: we then filter for valid rows via \texttt{INSERT} operations, yielding a refined dataframe $\mathbf{D}_{rc}$.

\noindent \textbf{Integrity Constraint Enforcement}\hspace{1em}
To ensure relational integrity, we apply a strict conflict resolution strategy on the cleaned dataframe $\mathbf{D}_{rc}$. 
1. Unique Constraint Resolution: For any column within $\mathbf{D}_{rc}$ that is designated as unique by $C^{unique}_i$, if duplicate values are present, we perform \textsc{Deduplicate}. For each set of entries sharing a duplicate value, we randomly retain a single row and discard all others.
2. Foreign Key Integrity: 
We resolve referential integrity based on the foreign key constraints $C^{foreign}_i$. 
Consider a foreign key column $c_{src}$ in table $T_{i}$ that references a column $c_{ref}$ in table  $T_{ref}$. 
Let $\mathbf{d}_{ref}$ be the complete set of existing values in $c_{ref}$. 
We apply an $\textsc{EnforceFK}$ procedure to $c_{src}$, where any value in $c_{src}$ is replaced by a valid value randomly sampled from $\mathbf{d}_{ref}$. 
This guarantees $\text{Dom}(T_{i}.c_{src}) \subseteq \text{Dom}(T_{ref}.c_{ref})$, after which the validated rows are committed to $\Omega$.

\subsection{Execution-Grounded Peer Review}
\label{sec:Execution-Grounded Peer Review}
Given a fully populated database $\Omega$ and a pool of candidate questions $Q$ from the upstream synthesis pipeline, our Execution-Grounded Peer Review mechanism curates high-quality Question-SQL pairs by screening for correctness and semantic alignment.

Building on established consensus-based selection strategies in LLM reasoning and program generation~\cite{selfconsistency,codet}, we assemble an ensemble of $t$ distinct LLMs, $\{L_1, L_2, \dots, L_t\}$, which act as peer reviewers. Crucially, these models are deliberately selected from diverse model families (e.g., Qwen~\cite{qwen3_coder}, DeepSeek~\cite{deepseek-r1}, Kimi~\cite{kimi-k2.5}, and GPT~\cite{gpt-4}) to mitigate the inherent biases of any single model architecture.
Given a question $q \in Q$ and the full database schema $\mathcal{S}$, each reviewer $L_j$ independently produces a tuple $(s_j,y_j)$, where $s_j$ is the complete CoT reasoning path and $y_j$ is the predicted SQL.

Rather than string matching or semantic similarity, we use execution-based validation to accommodate the many-to-one mapping from SQL to results, allowing syntactically different but logically equivalent queries to agree through identical execution outcomes.
Each generated SQL query $y_j$ is executed against the populated database $\Omega$ to obtain its execution result:
\begin{equation}
  r_j = \mathrm{Exec}(y_j, \Omega), \quad j = 1, 2, \dots, t
\end{equation}
We retain $\mathcal{R} = \{r_j \mid r_j \neq \emptyset \text{ and } r_j \text{ is valid}\}$, excluding runtime errors and empty results; the latter are non-discriminative and may form spurious consensus among incorrect queries.

We partition $\mathcal{R}$ into equivalence groups by result identity: all results that return identical row sets are assigned to the same group.\footnote{We follow the set-based execution comparison used by BIRD~\cite{bird}, a standard protocol in Text-to-SQL evaluation. Although no generic comparison criterion captures every aspect of SQL semantics, this protocol provides a reasonable and practically sufficient basis for execution-result agreement in our consensus setting.} Formally, this induces a partition of $\mathcal{R}$ into $m$ disjoint groups:
\begin{equation}
  \mathcal{R} = G_1 \cup G_2 \cup \dots \cup G_m, \quad G_i \cap G_j = \emptyset \ (\forall i \neq j)
\end{equation}
Let $G^* = \arg\max_{G_k \in \{G_1, \dots, G_m\}} |G_k|$ denote the largest consensus group; we accept a candidate question into the curated dataset if and only if
\begin{equation}
  |G^*| \ge \lceil \theta \cdot t \rceil
\end{equation}
where $\theta \in (0.5, 1]$ is the acceptance threshold.
When accepted, $G^*$ contains a set of results produced by different models, each traceable to its original output tuple $(s_j, y_j)$. 
We randomly select one such tuple from $G^*$ as the retained training target, avoiding potential bias toward any particular model.

Execution results provide a deterministic signal for comparing candidate outputs across models.
The resulting agreement is an automatic proxy for semantic correctness rather than a guarantee and may still preserve shared errors.
We analyze question screening and the complete consensus-supported target-construction step in Section~\ref{sec:ablation study}.

\subsection{Training Procedure}
\label{sec:training}
We first train on the consensus-supported Question-SQL pairs via SFT, then initialize an RL policy from the resulting checkpoint~\cite{sftrl} and optimize it with Group Relative Policy Optimization (GRPO)~\cite{grpo}.
During RL, the reward $R(y)$ is determined by comparing the execution feedback of the model-generated SQL $y$ and the consensus-supported target SQL $y^*$ on the populated database $\Omega$.
It is defined as:
\begin{equation}
\label{eq:reward function}
R(y) = \mathbb{I}\left( \mathrm{Exec}(y, \Omega)=\mathrm{Exec}(y^*, \Omega) \right),
\end{equation}
where $\mathbb{I}(\cdot)$ is the indicator function.
The reward is grounded in deterministic database execution, providing an objective training signal.
This is made possible by the populated database instances from our Code-Driven Database Population module, which provide the interactive execution environment required by RLVR.

%% file: chapters/experiments.tex
\section{Experiment}
\label{sec:Experiment}

\subsection{Benchmarks and Metrics}
We evaluate \textsc{BridgeSQL} on widely used Text-to-SQL benchmarks. 
Because our training data are constructed entirely independent of any target benchmark, all public benchmarks are treated as out-of-domain test sets, in contrast to augmentation methods that rely on target schemas.

We consider four standard benchmarks: Spider~\cite{spider} (2,147 examples), BIRD~\cite{bird} (1,534), Science Benchmark~\cite{sciencebenchmark} (299), and EHRSQL~\cite{ehrsql} (1,008). We also evaluate on three Spider variants: Spider-DK~\cite{spider-dk} (535), Spider-Syn~\cite{spider-syn} (1,034), and Spider-Realistic~\cite{spider-realistic} (508).

We use Execution Accuracy (EX) as the primary metric, which measures whether the predicted and gold SQL produce the same execution result on the target database.

\subsection{Implementation Details}
\label{sec:implementation}

\subsubsection{Data Construction}
\textsc{BridgeSQL} is pipeline-agnostic by design, using database schemas and Question-SQL pairs as its interface to upstream synthesis pipelines.
In our main experiments, we adopt \textsc{SynSQL}~\cite{omnisql} for its public availability and wide-domain coverage.
We additionally evaluate the same interface on \textsc{DuSQL}~\cite{dusql}, a Chinese Text-to-SQL synthesis pipeline, providing cross-source evidence across two distinct upstream pipelines (Section~\ref{sec:cross_source}).

We select 1,200 databases from the \textsc{SynSQL}-2.5M corpus via K-Means clustering~\cite{k-means} on qwen-text-embedding-v4 embeddings.
After foreign key and topology validation, 1,022 databases remain valid.
During the Code-Driven Database Population phase, each table is initialized with $n_0{=}1{,}000$ candidate records using Qwen3-Max and Kimi-K2.5, achieving a 99.2\% success rate (1,014 databases).
For Execution-Grounded Peer Review, the 155,584 candidate questions from the 1,014 successfully populated databases are evaluated using four candidate SQL queries, each accompanied by a CoT reasoning path.
Three candidates are generated by Qwen3-Coder-480B-A35B, DeepSeek-V3.2, and Kimi-K2.5, while the original SQL query and its accompanying CoT reasoning path provided by SynSQL constitute the fourth candidate.
We set $\theta{=}0.6$, requiring at least three of the four candidates to produce identical valid execution results.
This process retains 48,320 consensus-screened pairs (31.1\% of the evaluated pool), forming the \textsc{BridgeSQL}-48k dataset.
The \textsc{BridgeSQL}-5k subset consists of 98 databases and 5,204 pairs.

\subsubsection{Training Setup}
All experiments are conducted on 2 nodes, each with 4 NVIDIA A100 GPUs.
We use ms-swift (v3.11.0)~\cite{ms-swift} with DeepSpeed ZeRO-3 for both training phases.
For RLVR, we adopt GRPO~\cite{grpo} with a dynamic sampling strategy from DAPO~\cite{dapo} (up to 3 resampling iterations) to improve exploration efficiency.
SFT training completes in approximately 2-4 hours per model scale; RLVR training takes 8-16 hours.

Full prompt templates, training configurations, and evaluation commands are provided in our code repository.

\subsection{Main Results}

\begin{table*}[t]
    \caption{Main execution accuracy (\%) across seven benchmarks under different training recipes.}
    \centering
    \tiny
    \renewcommand{\arraystretch}{0.90}
    \setlength{\aboverulesep}{0.8pt}
    \setlength{\belowrulesep}{0.8pt}
    \resizebox{\textwidth}{!}{
        \begin{tabular}{llcccccccc}
            \toprule
            \textbf{Train Data} & \textbf{Training} & \textbf{\makecell{Spider\\Test}} & \textbf{\makecell{BIRD\\Dev}} & \textbf{\makecell{Science\\Benchmark}} & \textbf{EHRSQL} & \textbf{\makecell{Spider\\-DK}} & \textbf{\makecell{Spider\\-Syn}} & \textbf{\makecell{Spider\\-Realistic}} & \textbf{Avg} \\
            \midrule
            \rowcolor{gray!15}
            \multicolumn{10}{c}{\textbf{\textit{Qwen2.5-Coder-0.5B-Instruct}}} \\
            -- & -- & 34.0 & 7.4 & 10.4 & 5.4 & 32.3 & 26.0 & 26.8 & 20.3 \\
            \textsc{SynSQL}-50k & SFT & 50.8 & 23.9 & 19.1 & 12.9 & 45.6 & 38.1 & 42.9 & 33.3 \\
            \textsc{SingSQL}-34k & SFT & 40.5 & 11.5 & 9.4 & 9.2 & 34.0 & 24.1 & 31.1 & 22.8 \\
            \textsc{BridgeSQL}-5k & SFT+RLVR & 55.3 & 26.8 & 20.1 & 18.7 & 46.7 & 39.8 & 46.1 & 36.2 \\
            \textsc{BridgeSQL}-48k & SFT & 59.2 & 27.6 & 21.7 & 18.7 & 49.3 & 42.6 & 50.8 & 38.6 \\
            \textsc{BridgeSQL}-48k & SFT+RLVR & \textbf{61.1} & \textbf{32.4} & \textbf{23.1} & \textbf{21.1} & \textbf{52.3} & \textbf{49.7} & \textbf{56.7} & \textbf{42.4} \\
            
            \midrule
            \rowcolor{gray!15}
            \multicolumn{10}{c}{\textbf{\textit{Qwen2.5-Coder-1.5B-Instruct}}} \\
            -- & -- & 51.1 & 24.3 & 17.7 & 12.6 & 43.7 & 36.4 & 39.8 & 32.2 \\
            \textsc{SynSQL}-50k & SFT & 68.5 & 41.3 & 30.1 & 27.4 & 56.3 & 52.9 & 60.2 & 48.1 \\
            \textsc{SingSQL}-34k & SFT & 60.9 & 28.3 & 22.7 & 14.0 & 49.3 & 40.4 & 57.5 & 39.0 \\
            \textsc{BridgeSQL}-5k & SFT+RLVR & 67.9 & 41.7 & 24.4 & 31.4 & 59.8 & 53.6 & 64.2 & 49.0 \\
            \textsc{BridgeSQL}-48k & SFT & \textbf{71.0} & 45.1 & 31.4 & 28.1 & 61.1 & 59.4 & 67.5 & 51.9 \\
            \textsc{BridgeSQL}-48k & SFT+RLVR & \textbf{71.0} & \textbf{45.4} & \textbf{36.8} & \textbf{36.4} & \textbf{63.6} & \textbf{63.3} & \textbf{69.1} & \textbf{55.1} \\
            \midrule
            
            \rowcolor{gray!15}
            \multicolumn{10}{c}{\textbf{\textit{Qwen2.5-Coder-7B-Instruct}}} \\
            -- & -- & 74.9 & 48.9 & 41.1 & 20.6 & 63.2 & 63.2 & 67.3 & 54.2 \\
            \textsc{SynSQL}-50k & SFT & 75.7 & 53.6 & 37.8 & 34.6 & 63.0 & 65.6 & 73.6 & 57.7 \\
            \textsc{SynSQL}-2.5M & SFT & 76.7 & 56.0 & 37.1 & 32.3 & 64.3 & 66.3 & 74.2 & 58.2 \\
            \textsc{SingSQL}-34k & SFT & 71.2 & 45.4 & 33.1 & 21.6 & 58.9 & 55.0 & 69.7 & 50.7 \\
            \textsc{BridgeSQL}-5k & SFT+RLVR & \textbf{77.7} & 58.6 & 40.1 & 34.4 & \textbf{68.0} & \textbf{70.1} & 75.6 & 60.7 \\
            \textsc{BridgeSQL}-48k & SFT & 75.1 & 57.0 & 41.8 & 34.3 & 64.9 & 69.4 & \textbf{78.0} & 60.1 \\
            \textsc{BridgeSQL}-48k & SFT+RLVR & 77.1 & \textbf{58.7} & \textbf{46.5} & \textbf{38.0} & 65.6 & 69.0 & 77.2 & \textbf{61.7} \\
            
            \bottomrule
        \end{tabular}
    }
    \label{tab:main_results}
\end{table*}

The final results are reported in Table~\ref{tab:main_results}, where we compare SLMs trained on datasets produced by different synthesis methods across three scales of Qwen2.5-Coder~\cite{qwen2.5coder}. Our baselines include \textsc{SynSQL} and \textsc{SingSQL}\footnote{\textsc{SingSQL} uses schema from only one database in the BIRD development set (14 in total). We therefore treat \textsc{SingSQL}-34k as an out-of-domain baseline.}.
All baselines are re-evaluated from single training runs under our unified setup (M-Schema prompt format, set-match execution accuracy, no auxiliary modules such as value retrieval) for fair comparison.\footnote{Results may differ from original papers due to differences in prompt format, evaluation protocol, and preprocessing.}

\subsubsection{Curation improves generalization under matched SFT}
Under the same SFT-only recipe, \textsc{BridgeSQL}-48k outperforms \textsc{SynSQL}-50k by 5.3, 3.8, and 2.4 average EX points at the 0.5B, 1.5B, and 7B scales, respectively, and also achieves higher average EX than \textsc{SingSQL}-34k at all three scales.
At 7B, it further surpasses \textsc{SynSQL}-2.5M (60.1\% vs.\ 58.2\%) with roughly 52$\times$ fewer training pairs, demonstrating that the curated data itself provides a strong performance advantage under SFT alone, without relying on RLVR.

\subsubsection{RLVR provides complementary gains}
Adding RLVR to \textsc{BridgeSQL}-48k raises average EX from 38.6\% to 42.4\%, 51.9\% to 55.1\%, and 60.1\% to 61.7\% across the three model scales, yielding the highest average EX at each scale.
Moreover, \textsc{BridgeSQL}-5k with SFT+RLVR reaches 60.7\% at 7B, exceeding the SFT-only \textsc{SynSQL}-2.5M baseline despite using only 5.2k versus 2.5M training pairs.

\subsection{Ablation Study}
\label{sec:ablation study}

We analyze the two modules according to their functional roles rather than treating them as independent switches.
Database Population creates the executable environments used by both RLVR and execution-grounded Peer Review.
Table~\ref{tab:ablation_results} first examines its role in enabling RLVR and then uses SFT-only comparisons to analyze Peer Review.

\begin{table}[t]
\caption{Ablation results on seven benchmarks (macro EX, \%).}
\label{tab:ablation_results}
\centering
\footnotesize
\setlength{\tabcolsep}{2.8pt}
\renewcommand{\arraystretch}{1.00}
\begin{tabular*}{0.86\columnwidth}{@{\extracolsep{\fill}}lccccc@{}}
\multicolumn{6}{@{}l}{\textbf{(a) Code-Driven Database Population}}\\[-0.1ex]
\toprule
\textbf{Training data} & \textbf{\#Pairs} &
\multicolumn{2}{c}{\textbf{1.5B}} &
\multicolumn{2}{c}{\textbf{7B}} \\[-0.3ex]
\cmidrule(lr){3-4}\cmidrule(l){5-6}
 & & \textbf{SFT} & \textbf{+RLVR} & \textbf{SFT} & \textbf{+RLVR} \\[-0.15ex]
\midrule
\textsc{SynSQL}-15k    & 15.4k & 42.9 & 48.3 & 56.4 & 59.1 \\
\textsc{BridgeSQL}-5k  &  5.2k & 44.1 & 49.0 & 57.8 & 60.7 \\
\bottomrule
\end{tabular*}

\vspace{2.5ex}

\begin{tabular*}{0.86\columnwidth}{@{\extracolsep{\fill}}llcc@{}}
\multicolumn{4}{@{}l}{\textbf{(b) Execution-Grounded Peer Review}}\\[0.1ex]
\toprule
\textbf{Question selection} & \textbf{Supervision source}
 & \textbf{1.5B} & \textbf{7B} \\
\midrule
Random 5.2k      & Original \textsc{SynSQL} & 40.6 & 55.1 \\
Peer Review 5.2k & Original \textsc{SynSQL} & 41.3 & 55.5 \\
Peer Review 5.2k & Peer Review             & 44.1 & 57.8 \\
\bottomrule
\end{tabular*}
\end{table}

Panel (a) characterizes the enabling role of Database Population: converting empty schemas into executable databases makes execution-based rewards available for RLVR.
Adding RLVR improves \textsc{SynSQL}-15k from 42.9 to 48.3 at 1.5B and from 56.4 to 59.1 at 7B; \textsc{BridgeSQL}-5k improves from 44.1 to 49.0 and from 57.8 to 60.7.
Together, these results show that Database Population enables effective execution-based training for both the original and peer-reviewed data.

Panel (b) analyzes Peer Review along two dimensions.
Question selection determines whether the 5,204 training questions are randomly sampled or retained by Peer Review, whereas supervision source determines whether their targets (CoT and SQL) come from the original \textsc{SynSQL} trajectories or are refined by Execution-Grounded Peer Review.
All three SFT configurations contain 5,204 pairs and use the same training and evaluation setup.
For question selection, we fix the per-database sample counts and original \textsc{SynSQL} supervision, and compare random selection with Peer Review selection.
The Peer Review-selected questions yield modest gains over random selection (40.6 vs.\ 41.3 at 1.5B and 55.1 vs.\ 55.5 at 7B), suggesting that execution-based screening improves the quality of the question set itself, although question selection alone is not the primary source of the downstream improvement.
With the selected questions fixed, replacing the original \textsc{SynSQL} supervision with Peer Review supervision further improves performance from 41.3 to 44.1 and from 55.5 to 57.8.
The larger gains in this comparison show that Execution-Grounded Peer Review contributes most clearly through the training supervision it constructs.

\subsection{Analysis of Code-Driven Database Population}
\label{sec: Analysis of Code-Driven Database Population}
We evaluate the quality of populated databases from three perspectives: quantitative metrics, a qualitative case study, and robustness across independent population runs.
\subsubsection{Data Population Quality Analysis}
\begin{figure}[t]
  \centering
  \includegraphics[width=0.85\columnwidth]{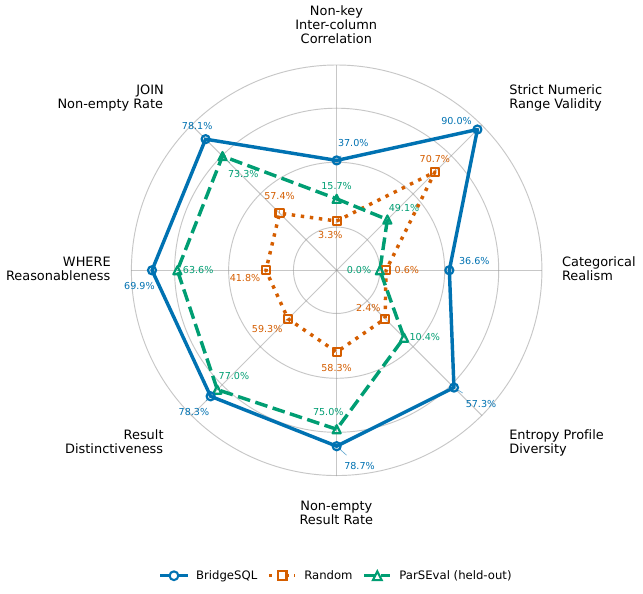}
  \caption{Data population quality across \textsc{BridgeSQL}, Random, and \textsc{ParSEval} (held-out) on 10 schemas. SQL-execution metrics use 30 held-out queries per schema. Each axis is independently and monotonically rescaled for readability; labels report the original percentages.}
  \label{fig:radar_quality}
\end{figure}

We use 8 complementary metrics grouped into \textit{Data Realism} and \textit{SQL Execution Quality}.
We compare \textsc{BridgeSQL} with a Random Baseline that uses type-matched Faker generators with PK/FK constraint satisfaction but no semantic guidance, and with the query-targeted test-database generator \textsc{ParSEval}~\cite{parseval}.
All methods use the same 10 schemas and a common evaluation workload.
Results are macro-averaged across schemas and visualized in Fig.~\ref{fig:radar_quality}; full metric definitions and protocol details are provided in the code repository.

\textit{Data Realism} uses four query-independent proxies: non-key inter-column correlation, strict numeric range validity, categorical realism, and entropy profile diversity.
They capture cross-column structure, adherence to schema-implied numeric domains, repeated low-cardinality text fields, and variation across normalized column-entropy profiles, respectively.
Under these proxies, \textsc{BridgeSQL} scores highest on all four axes. Random lacks most cross-column and categorical structure, while \textsc{ParSEval}'s query-targeted populations obtain lower database-wide scores on these proxies.

\textit{Held-out SQL Execution Quality} measures the non-empty result rate, result distinctiveness, WHERE-clause reasonableness, and JOIN non-empty rate on the common held-out workload.
\textsc{BridgeSQL} also scores highest on all four axes. \textsc{ParSEval} remains competitive on non-empty results (75.0\% vs. 78.7\%) and result distinctiveness (77.0\% vs. 78.3\%), consistent with its design for targeted SQL evaluation.
Overall, under this fixed protocol, \textsc{BridgeSQL} combines higher data-realism proxy scores with reusable execution support without conditioning population on the evaluation queries.

\subsubsection{Qualitative Case Study}
Table~\ref{tab:db_pop_case} compares the three population methods using representative values from customer and purchase records.
\textsc{BridgeSQL} produces plausible ages, valid gender categories, and recognizable payment methods, whereas Random generates out-of-range ages and unrelated strings; \textsc{ParSEval} produces extreme ages and opaque tokens, consistent with its focus on compact, query-targeted test instances.
Consequently, \texttt{age > 50 AND gender = 'Female'} matches 260 \textsc{BridgeSQL} records but none in the baselines, whose instances lack the required semantic category.
This illustrates that structural validity alone may not support ordinary semantic conditions or provide informative execution feedback.

\begin{table}[t]
\centering
\caption{Case study: semantic data population enables meaningful query execution.}
\label{tab:db_pop_case}
\footnotesize
\setlength{\tabcolsep}{3.5pt}
\renewcommand{\arraystretch}{1.20}
\begin{tabularx}{0.90\linewidth}{@{}X@{}}
\toprule
\textbf{Query:} \texttt{SELECT COUNT(*) FROM customers WHERE age > 50 AND gender = 'Female'} \\
\bottomrule
\end{tabularx}

\vspace{0.2em}
\begin{tabular*}{0.90\linewidth}{@{\extracolsep{\fill}}l|r l l|c@{}}
\textbf{Method} & \textbf{\texttt{age}} & \textbf{\texttt{gender}} & \textbf{\texttt{payment}} & \textbf{Result} \\
\midrule
\textbf{\textsc{BridgeSQL}} &
\makecell[r]{64\\53} &
\makecell[l]{Female\\Female} &
\makecell[l]{Bank Transfer\\Debit Card} &
\cellcolor{green!8}\textbf{260 rows} \\
\specialrule{0.3pt}{1pt}{1pt}
\textbf{Random} &
\makecell[r]{9{,}994\\9{,}689} &
\makecell[l]{reason\\success} &
\makecell[l]{have\\summer} &
\cellcolor{red!8}\textbf{0 rows} \\
\specialrule{0.3pt}{1pt}{1pt}
\textbf{\textsc{ParSEval}} &
\makecell[r]{23{,}463\\95} &
\makecell[l]{gehexnttil\\gen\_b0coar} &
\makecell[l]{pay\_1omhdl\\pay\_1sljcn} &
\cellcolor{red!8}\textbf{0 rows} \\
\bottomrule
\end{tabular*}
\end{table}

\subsubsection{Robustness across Database Populations}
Code-Driven Database Population involves randomness at multiple stages (LLM code generation, data sampling, constraint enforcement).
A natural concern is whether the curation outcome is sensitive to a particular population instance.

\begin{figure}[t]
\centering
\begin{tikzpicture}[
  data/.style={draw, inner sep=3pt, font=\scriptsize, minimum height=0.45cm, align=center},
  proc/.style={draw, rounded corners=3pt, inner sep=3pt, font=\scriptsize, minimum height=0.45cm, align=center},
  note/.style={font=\tiny\itshape, text=gray!70!black},
  arrow/.style={->, >=stealth}
]

\node[data, fill=gray!10] (schema) at (0, 0) {Same Schema $\mathcal{S}$};

\node[proc, fill=blue!8] (popA) at (-2.3, -0.8) {DB Population\\(run 1)};
\node[proc, fill=blue!8] (popB) at (2.3, -0.8) {DB Population\\(run 2)};

\node[data] (instA) at (-2.3, -1.7) {Instance $\Omega_A$};
\node[data] (instB) at (2.3, -1.7) {Instance $\Omega_B$};
\node[note, align=center] at (0, -1.7) {different records,\\same schema};

\node[data, fill=yellow!12] (sqls) at (0, -2.5) {Same Reviewer SQLs};

\node[proc] (execA) at (-2.3, -3.3) {Execute on $\Omega_A$};
\node[proc] (execB) at (2.3, -3.3) {Execute on $\Omega_B$};

\node[data] (curA) at (-2.3, -4.1) {Curation\\Result A};
\node[data] (curB) at (2.3, -4.1) {Curation\\Result B};

\node[proc, fill=green!10] (compare) at (0, -4.9) {Result Agreement: \textbf{94.1\%}};

\draw[arrow] (schema) -- (popA);
\draw[arrow] (schema) -- (popB);
\draw[arrow] (popA) -- (instA);
\draw[arrow] (popB) -- (instB);
\draw[arrow] (instA) -- (execA);
\draw[arrow] (instB) -- (execB);
\draw[arrow] (sqls) -- (execA);
\draw[arrow] (sqls) -- (execB);
\draw[arrow] (execA) -- (curA);
\draw[arrow] (execB) -- (curB);
\draw[arrow] (curA) -- (compare);
\draw[arrow] (curB) -- (compare);

\end{tikzpicture}
\caption{Robustness evaluation. The same schema is populated independently twice, producing instances with different records. Identical reviewer SQLs are executed on both; curation decisions agree 94.1\% of the time, confirming stability across population randomness.}
\label{fig:robustness}
\end{figure}
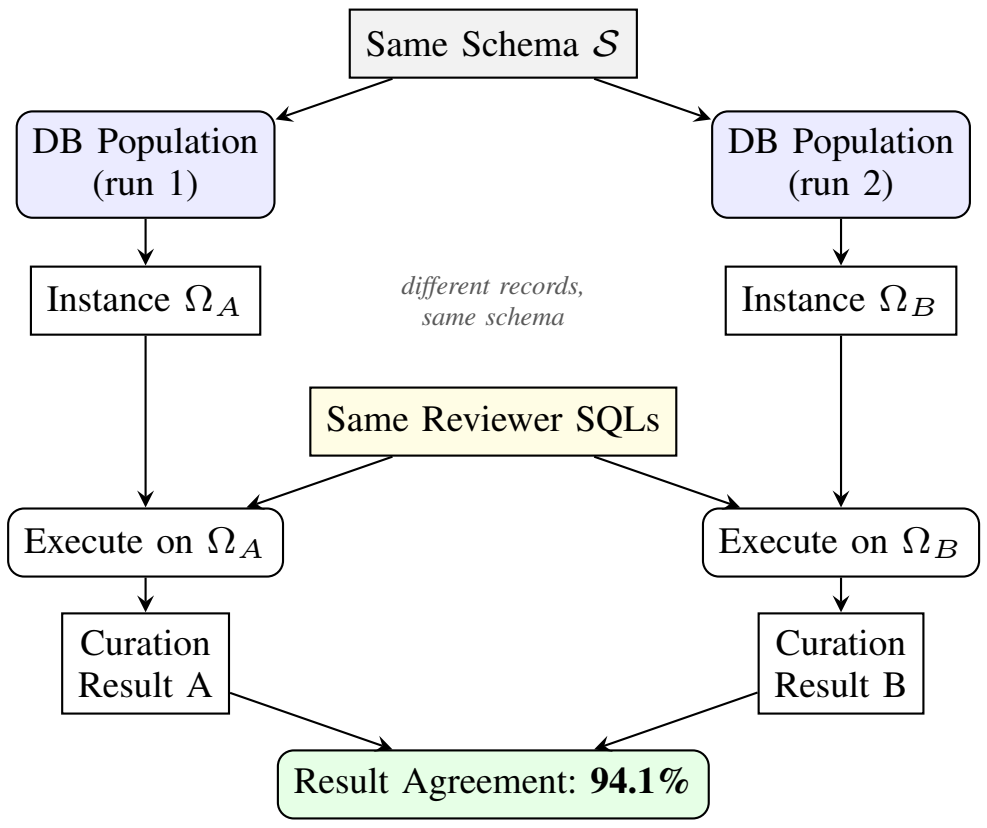

As illustrated in Fig.~\ref{fig:robustness}, we execute the entire population pipeline independently twice on each of 35 schemas (5{,}522 candidate questions), producing two instances ($\Omega_A$ and $\Omega_B$) with identical structure but entirely different data records.
Since reviewer models take only the question and schema as input, the same set of reviewer SQLs is generated regardless of which instance exists.
These SQLs are then executed against $\Omega_A$ and $\Omega_B$ separately, yielding potentially different results due to different underlying records. 
The consensus threshold is applied independently, producing a curation result (retain or discard) for each question under each instance.

The average result agreement is \textbf{94.1\%} ($\sigma{=}3.0\%$), ranging from 86.2\% to 99.4\% per database. Only 328 of 5{,}522 questions (5.9\%) receive divergent decisions(retain vs. discard), distributed symmetrically (174 vs.\ 154) with no systematic bias.
These divergences correspond to boundary queries sensitive to specific values.
The small and symmetric divergence indicates limited sensitivity to particular records.

\subsection{Analysis of Execution-Grounded Peer Review}
\label{sec:Analysis of Execution-based Peer Review}
We analyze the peer review mechanism from four aspects: threshold selection, SQL complexity retention, difficulty-stratified performance, and a qualitative case study.
\subsubsection{Threshold Selection}
In our peer review setup with $t{=}4$ LLMs, the consensus threshold $\theta{=}0.6$ requires at least 3 out of 4 models to produce identical execution results for a sample to be accepted.
$\theta{=}0.5$ is excluded as it would admit 2-vs-2 splits with no majority for adjudication.
Empirically, raising the threshold to $\theta{=}1.0$ retains only 17.9\% of candidates; the resulting model scores 28.5\% vs.\ 29.6\% at $\theta{=}0.6$ on Qwen2.5-Coder-0.5B, confirming that the 3/4 majority strikes a better balance between quality and quantity.
Exploring larger reviewer ensembles ($t > 4$) with finer-grained threshold tuning is left for future work.

\subsubsection{SQL Complexity}
A natural concern is whether majority consensus systematically filters out complex queries, retaining only easy samples that all models can solve.
To investigate this, we compare the SQL complexity of \textsc{BridgeSQL} against the original \textsc{SynSQL} candidate pool and two human-curated training sets in Table~\ref{tab:sql_complexity}.

\begin{table}[t]
\caption{SQL complexity comparison across datasets.}
\centering
\footnotesize
\setlength{\tabcolsep}{2.5pt}
\renewcommand{\arraystretch}{1.05}
\begin{tabular}{lccccccc}
\toprule
\textbf{Dataset} & \textbf{\makecell{Mean\\Len.}} &
\textbf{JOIN} & \textbf{\makecell{GROUP\\BY}} &
\textbf{\makecell{Sub-\\query}} &
\textbf{HAVING} & \textbf{CTE} &
\textbf{\makecell{Win.\\Func.}} \\
\midrule
BIRD Train & 170 & 76.5\% & 10.7\% & 7.8\% & 1.5\% & 0.0\% & 0.1\% \\
Spider Train & 123 & 44.0\% & 22.6\% & 15.6\% & 5.2\% & 0.0\% & 0.0\% \\
\midrule
\textsc{SynSQL} & 581 & 90.7\% & 65.3\% & 50.5\% & 19.7\% & 42.0\% & 24.3\% \\
\textsc{BridgeSQL} & 342 & 82.5\% & 50.2\% & 29.5\% & 15.4\% & 19.3\% & 10.9\% \\
\bottomrule
\end{tabular}
\label{tab:sql_complexity}
\end{table}

Compared with the original \textsc{SynSQL} pool, the retained \textsc{BridgeSQL} set shifts toward lower syntactic complexity: CTE and window-function prevalence drops from 42.0\% and 24.3\% to 19.3\% and 10.9\%, respectively, although both remain well above their prevalence in BIRD and Spider.
A sample-aligned audit likewise finds below-average acceptance for these constructs, particularly recursive CTEs, LAG/LEAD, and window aggregates, indicating that structurally complex SQL is less likely to reach consensus.

\subsubsection{Difficulty-Stratified Evaluation}
To further validate that the retained data provides effective training signal across difficulty levels, we evaluate on the BIRD Dev set, stratified by its official difficulty labels
(Table~\ref{tab:difficulty_eval}).

\begin{table}[t]
\caption{Execution accuracy on BIRD Dev by difficulty level
(Qwen2.5-Coder-7B).}
\centering
\small
\setlength{\tabcolsep}{3pt}
\renewcommand{\arraystretch}{1.05}
\begin{tabular}{lccc}
\toprule
\textbf{Difficulty} & \textbf{Base} & \textbf{\textsc{SynSQL}-2.5M} &
\textbf{\textsc{BridgeSQL}-48k} \\
\midrule
Simple (925) & 57.4 & 62.4 & \textbf{65.7} \\
Moderate (464) & 38.4 & 48.3 & \textbf{50.2} \\
Challenging (145) & 28.3 & 40.0 & \textbf{41.4} \\
\midrule
Overall (1534) & 48.9 & 56.0 & \textbf{58.7} \\
\bottomrule
\end{tabular}
\label{tab:difficulty_eval}
\end{table}

\textsc{BridgeSQL}-48k improves over both the base model and \textsc{SynSQL}-2.5M in all three BIRD difficulty strata, with the largest gain over the base model on challenging queries (+13.1 percentage points), showing that the gains extend beyond simple queries.

\subsubsection{Qualitative Analysis}
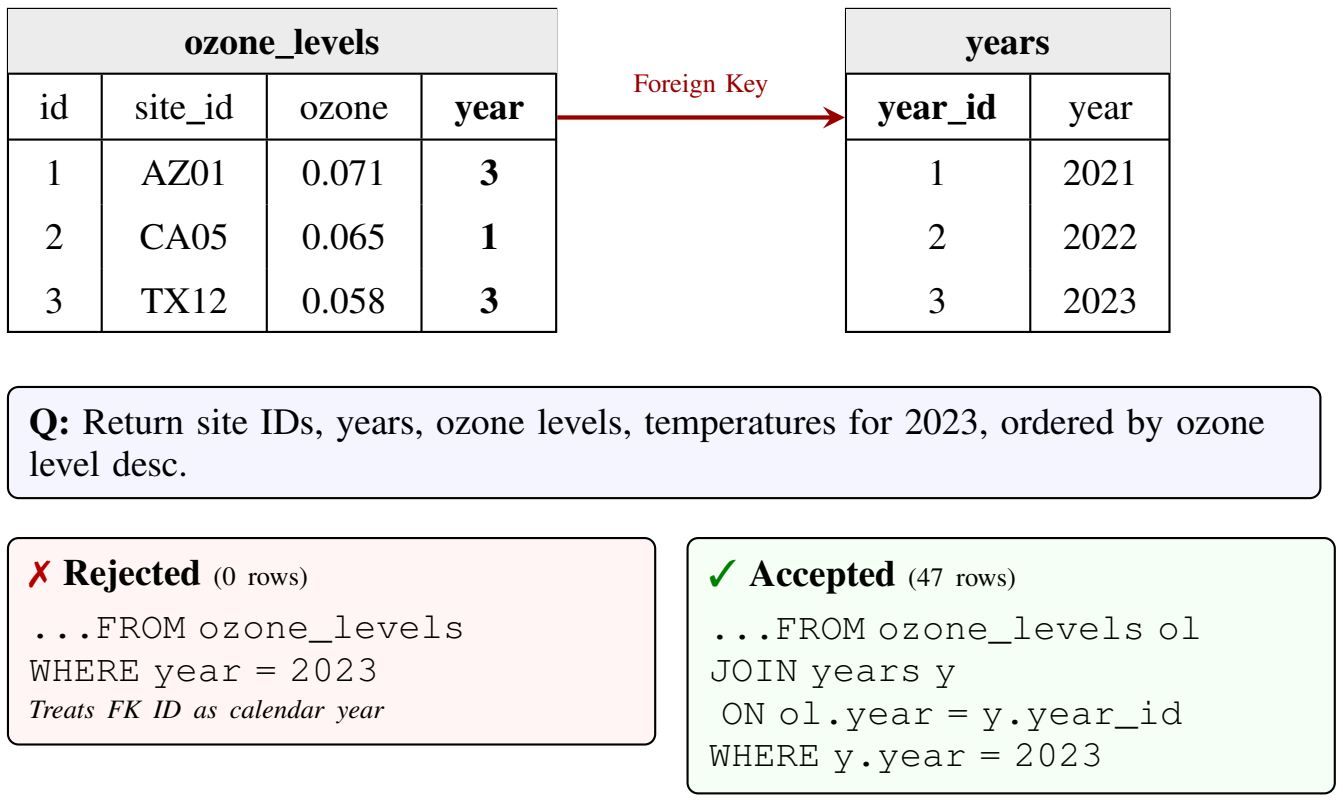
\begin{figure}[t]
\centering
\begin{tikzpicture}[
  fkarrow/.style={->, thick, red!60!black, >=stealth},
  boxstyle/.style={draw, rounded corners=2pt, inner sep=4pt}
]

\node[draw, inner sep=0pt] (otbl) at (0, 0) {
\begin{tabular}{c|c|c|c}
\multicolumn{4}{c}{\cellcolor{gray!15}\scriptsize\textbf{ozone\_levels}} \\
\hline
\scriptsize id & \scriptsize site\_id & \scriptsize ozone & \scriptsize \textbf{year} \\
\hline
\scriptsize 1 & \scriptsize AZ01 & \scriptsize 0.071 & \scriptsize \textbf{3} \\
\scriptsize 2 & \scriptsize CA05 & \scriptsize 0.065 & \scriptsize \textbf{1} \\
\scriptsize 3 & \scriptsize TX12 & \scriptsize 0.058 & \scriptsize \textbf{3} \\
\end{tabular}
};

\node[draw, inner sep=0pt] (ytbl) at (4.8, 0) {
\begin{tabular}{c|c}
\multicolumn{2}{c}{\cellcolor{gray!15}\scriptsize\textbf{years}} \\
\hline
\scriptsize \textbf{year\_id} & \scriptsize year \\
\hline
\scriptsize 1 & \scriptsize 2021 \\
\scriptsize 2 & \scriptsize 2022 \\
\scriptsize 3 & \scriptsize 2023 \\
\end{tabular}
};

\draw[fkarrow] ([yshift=0.35cm]otbl.east) -- node[above, font=\tiny, text=red!60!black] {Foreign Key} ([yshift=0.35cm]ytbl.west);

\node[boxstyle, fill=blue!4, text width=8.4cm, font=\scriptsize, below=0.35cm of otbl.south west, anchor=north west] (question) {
\textbf{Q:} Return site IDs, years, ozone levels, temperatures for 2023, ordered by ozone level desc.
};

\node[boxstyle, fill=red!4, text width=4.0cm, font=\scriptsize, below=0.25cm of question.south west, anchor=north west] (bad) {
\textbf{\textcolor{red!70!black}{\ding{55}} Rejected} {\tiny(0 rows)}\\[2pt]
\texttt{...FROM ozone\_levels}\\
\texttt{WHERE year = 2023}\\[-1pt]
{\tiny\textit{Treats FK ID as calendar year}}
};

\node[boxstyle, fill=green!4, text width=4.0cm, font=\scriptsize, right=0.2cm of bad.north east, anchor=north west] (good) {
\textbf{\textcolor{green!50!black}{\ding{51}} Accepted} {\tiny(47 rows)}\\[2pt]
\texttt{...FROM ozone\_levels ol}\\
\texttt{JOIN years y}\\
\texttt{~ON ol.year = y.year\_id}\\
\texttt{WHERE y.year = 2023}
};

\end{tikzpicture}
\caption{Peer review case study. The \texttt{year} column stores FK IDs (1, 2, 3), not calendar years. Execution on populated data rejects the incorrect SQL (0 rows) and accepts the JOIN-based alternative (47 rows).}
\label{fig:peer_review_case}
\end{figure}

Fig.~\ref{fig:peer_review_case} presents a representative case where execution-grounded peer review detects an error that surface-level verification cannot catch.
The column \texttt{ozone\_levels.year} is a foreign key storing integer IDs (1, 2, 3), but its name misleadingly suggests calendar years. The upstream synthesis pipeline generates the SQL \texttt{WHERE year = 2023} based on lexical matching between the question token ``2023'' and the column name ``year''---a schema-linking error that passes semantic-level validation since the SQL is syntactically correct and semantically plausible.

However, when executed against the populated database, this query returns zero rows because no FK ID equals 2023. 
Our peer review mechanism flags this discrepancy: the majority of reviewer models independently produce the correct JOIN-based alternative, which resolves the FK relationship and returns 47 rows.
The consensus execution result rejects the erroneous sample and retains the corrected version.
This illustrates the core value of \textsc{BridgeSQL} as a refinement framework: by bridging the Synthesis-Execution Gap with populated databases, errors invisible to upstream structural or semantic checks become detectable through execution feedback, yielding higher-quality training data.

\subsection{Cost Analysis}
\label{sec:cost_analysis}

We report estimated LLM API usage and monetary cost together with end-to-end wall-clock time for producing \textsc{BridgeSQL}-48k (48,320 question-SQL pairs).
Detailed pricing assumptions and cost calculations are provided in our code repository.

\begin{table}[t]
\caption{Estimated LLM API cost and end-to-end runtime for \textsc{BridgeSQL}-48k.}
\centering
\small
\setlength{\tabcolsep}{3pt}
\renewcommand{\arraystretch}{1.05}
\begin{tabular}{lcccc}
\toprule
\textbf{Module} & \textbf{\makecell{Input\\(M tok.)}} & \textbf{\makecell{Output\\(M tok.)}} & \textbf{\makecell{Cost\\(USD)}} & \textbf{Wall Time} \\
\midrule
DB Population & 10.22 & 4.09 & 18.53 & \raise.17ex\hbox{$\scriptstyle\sim$}4h \\
Peer Review & 251.47 & 44.62 & 527.14 & \raise.17ex\hbox{$\scriptstyle\sim$}40h \\
\midrule
Total & 261.69 & 48.71 & 545.67 & \raise.17ex\hbox{$\scriptstyle\sim$}44h \\
\bottomrule
\end{tabular}
\label{tab:cost_breakdown}
\end{table}

The reported wall-clock time covers the full pipeline, including LLM calls, SQL execution, and retries.
Since queries run over tables populated at roughly the $10^3$-row scale, SQL execution is negligible relative to LLM API latency and is not itemized separately.
The monetary cost covers LLM API usage only and excludes model training and hardware costs.
As shown in Table~\ref{tab:cost_breakdown}, the total API cost is approximately \$546, translating to \$0.011 per refined Question-SQL pair.
In comparison, human annotation by SQL specialists costs approximately \$4 per sample, producing the same 48k pairs would require roughly \$192,000, approximately 350$\times$ the cost of our fully automated pipeline.
This demonstrates the practical scalability of our framework.

\subsection{Cross-Source Generalization}
\label{sec:cross_source}

To provide empirical evidence for \textsc{BridgeSQL}'s pipeline-agnostic design, we apply the full framework to \textsc{DuSQL}~\cite{dusql}, a distinct Chinese Text-to-SQL synthesis pipeline.
Our framework successfully populates 185 databases and retains 5,001 consensus-screened pairs.
We compare three settings on Qwen2.5-Coder-0.5B (Table~\ref{tab:cross_source}).

\begin{table}[t]
  \caption{Cross-source generalization on \textsc{DuSQL} (Qwen2.5-Coder-0.5B).}
  \centering
  \small
  \setlength{\tabcolsep}{2pt}
  \renewcommand{\arraystretch}{1.05}
  \begin{tabular}{lccccc}
  \toprule
  \textbf{Train Data} & \textbf{Spider} & \textbf{BIRD} & \textbf{\makecell{Spider\\-DK}} & \textbf{\makecell{Spider\\-Syn}} & \textbf{Avg$^\dagger$} \\
  \midrule
  \textsc{DuSQL} (SFT) & 39.5 & 6.8 & 35.9 & 30.5 & 24.2 \\
  \textsc{BridgeSQL} (SFT) & 47.7 & 12.8 & 42.4 & 35.5 & 29.1 \\
  \textsc{BridgeSQL} (SFT+RLVR) & 52.6 & 15.8 & 43.9 & 39.1 & 32.2 \\
  \bottomrule
  \multicolumn{6}{l}{\scriptsize $^\dagger$Average over all 7 benchmarks.}
  \end{tabular}
  \label{tab:cross_source}
\end{table}

With less than one-fourth of the data, \textsc{BridgeSQL} already outperforms the original data (+4.9 avg with SFT alone).
Adding RLVR, enabled by populated databases, further improves to 32.2\% (+8.0 over original).
Together with the \textsc{SynSQL} results, these findings show that the same interface and verification procedure yield consistent gains across two distinct upstream synthesis pipelines.

%% file: chapters/conclusion.tex
\section{Conclusion}
\label{sec:conclusion}

We identify the Synthesis-Execution Gap in existing from-scratch Text-to-SQL data synthesis: upstream pipelines produce structurally rich schemas and candidate queries, yet often lack sufficiently informative populated databases to support rigorous execution-grounded quality verification and training.
To address this gap, we propose \textsc{BridgeSQL}, a pipeline-agnostic, execution-grounded framework for data curation designed as a downstream stage of from-scratch synthesis pipelines.
\textsc{BridgeSQL} introduces two complementary mechanisms: Code-Driven Database Population transforms empty schemas into realistic, large-scale databases, and Execution-Grounded Peer Review uses multi-model agreement on execution results to filter candidate questions and construct training targets.
Together, these components produce curated datasets that naturally support both SFT and RLVR training.
Under SFT alone, a 7B model trained on \textsc{BridgeSQL}-48k achieves 60.1\% average execution accuracy across seven cross-domain benchmarks, surpassing the SFT-only \textsc{SynSQL}-2.5M baseline (58.2\%) with roughly 52$\times$ fewer training pairs.
This establishes that the curated data is already strong independently of RLVR.
RLVR then provides complementary gains, raising \textsc{BridgeSQL}-48k to 61.7\% and enabling \textsc{BridgeSQL}-5k to reach 60.7\%.

\noindent \textbf{Limitations} \hspace{1em}
Our current implementation targets SQLite and uses topological population over acyclic foreign-key dependencies; more general dependency structures may require additional coordination.
Execution-grounded peer review remains an automatic proxy for correctness and cannot guarantee annotation accuracy.
Finally, our population comparison is limited to comparisons against a type-matched random baseline and \textsc{ParSEval} on 10 schemas, and the end-to-end comparison does not disentangle database population from RLVR.
The matched SFT controls use a single seed, and the target-construction contrast remains conditional on consensus-retained questions and does not disentangle reviewer candidate quality from execution-based consensus restriction; broader query-aware comparisons and multi-seed controls remain future work.